\documentclass[lettersize,journal]{IEEEtran}
\usepackage{amsmath,amsfonts}
\usepackage{bm}
\usepackage{algorithmic}
\usepackage{algorithm}
\usepackage{amssymb} 
\usepackage{array}
\usepackage[caption=false,font=normalsize,labelfont=sf,textfont=sf]{subfig}
\usepackage{textcomp}
\usepackage{stfloats}
\usepackage{url}
\usepackage{verbatim}
\usepackage{graphicx}
\usepackage{multirow}
\usepackage{cite}
\usepackage{booktabs}
\usepackage{tabularx}
\usepackage{framed}
\usepackage{makecell}
\usepackage[ colorlinks=true, linkcolor=blue, citecolor=green, urlcolor=blue]{hyperref}
\usepackage[table]{xcolor}
\definecolor{mycyan}{HTML}{EAEAEA} 
\begin{document}

\title{Suppressed Visual Representations Resurge  via \\Knowledge  Internalization in Multimodal Reinforcement Learning}

\author{Yanping Wu,
        Zhihao Lin\IEEEauthorrefmark{1},
        Lin Wu,
        Lanjin Wang,
        Chongfeng Wei
\thanks{\IEEEauthorrefmark{1}Zhihao Lin is the corresponding author.}
\thanks{Yanping Wu, Lin Wu, Lanjin Wang, and Chongfeng Wei are with the James Watt School of Engineering, University of Glasgow, Glasgow, G12 8QQ, United Kingdom (e-mail: 3066431W@student.gla.ac.uk;  l.wu.1@research.gla.ac.uk; 2987399W@student.gla.ac.uk; Chongfeng.Wei@glasgow.ac.uk).}
\thanks{Zhihao Lin is with the Graduate School of Information Science and Technology, The University of Osaka, Suita, Osaka 565-0871, Japan (e-mail: zhihao.lin@ist.osaka-u.ac.jp).}}



\maketitle

\newcommand{\model}{ViRe}

\begin{abstract}
Visual modality suppression poses a significant challenge in multimodal reinforcement learning. Images carry rich scene information, yet their representations often develop more slowly than those learned from low-dimensional structured inputs and therefore receive progressively lower attention during fusion.
Existing methods mitigate this imbalance through training schedules, gradient modulation, representation-level constraints, and modality dropout, but the training dynamics that progressively suppress visual learning remain insufficiently understood.
We identify a self-reinforcing loop consistent with this suppression: attention weights directly scale visual-encoder gradients, so lower visual attention can weaken parameter updates and slow representation learning, while the resulting representations may receive still lower attention, potentially driving visual-encoder gradients into dormancy.
To break this loop, we propose Visual Resurgence, which casts task-relevant knowledge from the early-dominant structured modality as an auxiliary prediction target for a perceptual pathway that does not access the dominant modality.
The resulting prediction error supplies gate-bypassing gradients, while dominant-modality masking and ranking supervision promote attention reallocation toward vision, thereby preventing visual-gradient dormancy and sustaining visual-encoder learning.
Highway-driving experiments show that our method sustains visual-encoder gradients, restores visual attention, and improves reward without gradient monitoring or rescaling.
When both the dominant structured input and the external safety shield are removed at deployment, our method degrades more gracefully than the baseline, suggesting that its perceptual representations retain task-relevant knowledge.

\end{abstract}

\begin{IEEEkeywords}
Attention-based fusion, autonomous driving, modality imbalance,
multimodal reinforcement learning, visual representation learning.
\end{IEEEkeywords}

\section{Introduction}
\label{sec:introd}
\IEEEPARstart{V}{isual} observations preserve rich information such as scene layout, object appearance, and agent interactions, and thus serve as an essential source for understanding dynamic environments in autonomous driving and robotic decision-making~\cite{lange2012autonomous,chen2020learning,Pinto-RSS-18}.
In multimodal reinforcement learning and decision-making systems, images are often jointly modeled with kinematic states, task-relevant priors, or other sensory inputs, combining the richness of visual perception with the explicit and readily exploitable cues provided by structured information~\cite{baltruvsaitis2018multimodal,liu2017learning,chen2022visuo}.
Attention-based fusion adaptively allocates the contribution of each modality according to the current input, and has therefore become a key mechanism for integrating heterogeneous representations~\cite{nagrani2021attention,prakash2021multi,bai2022transfusion}.
However, different modalities form effective representations at different rates~\cite{wang2020makes,huang2022modality,du2023uni}.
This disparity can cause some modalities to dominate joint training while others remain under-optimized, giving rise to modality competition and suppression~\cite{wu2022characterizing,zhang2024multimodal}.
In our setting, low-dimensional structured inputs provide direct and readily exploitable task signals early in training, whereas the visual encoder must gradually learn effective features from high-dimensional pixels.
\begin{figure}[h]
\centering
\includegraphics[width=0.48\textwidth]{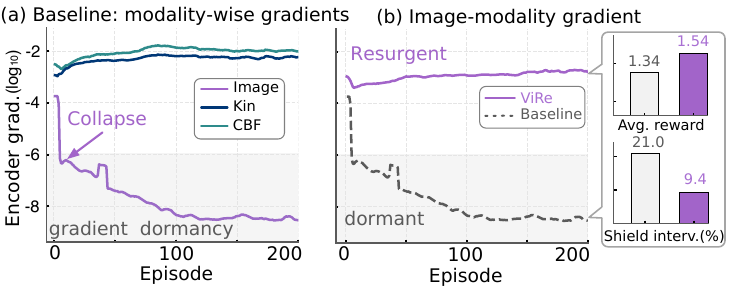} 
\caption{Visual-gradient dormancy and resurgence during training.
(a) Under the baseline, the visual-encoder gradient norm drops sharply early in training and then declines more slowly within the dormant region (shaded).
(b) \model\ sustains active visual gradients and prevents their collapse.
The bars compare evaluation reward and shield-intervention rate, showing improved driving performance with fewer interventions.}
\label{fig:introd}
\end{figure}

Prior work shows that modality competition can persist during joint training~\cite{wang2020makes,huang2022modality,du2023uni}. 
In the attention-based fusion considered here, we show that this disparity can be progressively amplified through attention--gradient coupling.
Attention weights determine each modality's contribution to the fused representation~\cite{nagrani2021attention}.
Crucially, these weights also directly scale the task gradients backpropagated to the corresponding encoders, coupling modality selection with representation learning.
When the visual modality receives low attention weights before its encoder has learned effective representations, the task gradients reaching the visual encoder are weakened accordingly; the insufficient parameter updates can in turn hinder further development of the visual representations, which may then receive even lower attention. 
This can form a self-reinforcing loop of ``low attention $\rightarrow$ weak gradients $\rightarrow$ slow representation learning $\rightarrow$ lower attention,'' potentially driving the visual-encoder gradients into dormancy, as analyzed in Sec.~\ref{sec:suppression}.
As shown in Fig.~\ref{fig:introd}(a), visual gradients under the baseline fall into dormancy early in training, making the policy increasingly dependent on the easier-to-learn structured modality and limiting the effective contribution of rich visual information to decision-making.

To address this, existing approaches schedule the pace of each modality's learning via curriculum learning or learning-rate scheduling~\cite{zhou2023intra,yao2022modality}, normalize modality-specific features and classifier weights~\cite{xu2023mmcosine}, rescale per-modality gradients at the optimization level~\cite{peng2022balanced,li2023boosting}, adaptively reweight modality-specific and fused losses according to their overfitting and generalization behavior~\cite{wang2020makes}, or apply modality dropout to reduce dependence on individual modalities and improve robustness to missing inputs~\cite{neverova2015moddrop}.
Generic modality dropout reduces reliance on individual inputs, but does not explicitly use task-relevant knowledge from the dropped modality to supervise the remaining perceptual pathway.

Despite their success, most existing methods explicitly target modality imbalance itself, leaving its underlying training dynamics insufficiently explained.
Specifically, feature normalization aligns representation geometry but does not directly regulate modality-specific gradient flow; scheduling and gradient rescaling often depend on predefined schedules or continual monitoring and primarily alleviate the imbalance without addressing its cause.
These limitations leave the self-reinforcing loop described above unaddressed.
This raises an important yet unexplored question:
\begin{framed}
\textit{Can we break this self-reinforcing loop and prevent visual-gradient dormancy without explicit gradient monitoring or rescaling?}
\end{framed}

In this work, we answer this question by proposing \model\ (\underline{Vi}sual \underline{Re}surgence).
\textbf{First}, we identify a self-reinforcing loop consistent with the observed suppression dynamics, in which declining visual attention weakens visual-encoder gradients, while the resulting slow representation learning can further reduce visual attention (Fig.~\ref{fig:introd}(a)).
\textbf{Second}, \model\ casts task-relevant knowledge from the structured modality that dominates early in training as an auxiliary prediction target, generating a gate-bypassing gradient that directly updates the visual and kinematic encoders.
\textbf{Third}, dominant-modality masking (DMM) removes state-dependent information from the dominant channel, while ranking supervision preserves its action-preference signal under masked observations, encouraging attention reallocation toward vision.
Together, these mechanisms sustain visual-encoder updates when the task-gradient path through Gated Fusion is attenuated, preventing visual-gradient dormancy and promoting visual-attention recovery.
This resurgence requires no monitoring of modality imbalance, gradient rescaling, or hand-designed training schedules.
Notably, \model\ does not modify the main-task architecture and can be integrated into attention-based multimodal policies.

We evaluate \model\ on a highway-driving task with images and low-dimensional structured inputs.
\model\ sustains active visual-encoder gradients, restores visual attention, and improves reward without explicit gradient monitoring or rescaling (Fig.~\ref{fig:introd}(b)).
At deployment, when both the dominant structured modality and the runtime shield are removed, the model degrades gracefully and substantially outperforms the baseline under the same condition, indicating that the remaining perceptual representations retain task-relevant knowledge from that modality. Our key contributions are:
\begin{itemize}
\item We provide a gradient-level analysis identifying a self-reinforcing loop between attention allocation and representation learning that is consistent with the observed visual modality suppression in attention-based fusion.
\item We propose \model, which combines gate-bypassing gradients, DMM, and ranking supervision without explicit gradient monitoring or rescaling.
\item Highway-driving experiments demonstrate visual-gradient resurgence,
improved performance, and task-relevant knowledge retention under
deployment-time removal of the dominant structured modality.
\end{itemize}

\section{Related Work}
\textbf{Multimodal Fusion and Visual Modality Imbalance.}
Multimodal fusion has evolved from early fusion~\cite{baltruvsaitis2018multimodal} and late fusion~\cite{simonyan2014two} to explicit cross-modal interaction~\cite{zadeh2017tensor,liu2018efficient,fukui2016multimodal} and attention-based fusion~\cite{tsai2019multimodal,nagrani2021attention}.
In multimodal policy learning, gated and cross-modal attention have been used to combine visual observations with language instructions~\cite{chaplot2018gated} or tactile feedback~\cite{lee2025grasping}.
However, effective fusion does not necessarily ensure balanced optimization: modalities can form effective representations at different rates, allowing some to dominate joint training while others remain under-optimized~\cite{wang2020makes,peng2022balanced,huang2022modality} or even collapse~\cite{chaudhuri2025closer}.
Yet how attention-based fusion sustains visual-gradient suppression remains underexplored.

\textbf{Modality Rebalancing, Dropout, and Gradient Modulation.}
To mitigate modality imbalance, existing methods explicitly regulate the learning process of different modalities at the loss, gradient, or representation level~\cite{kontras2024improving}.
Feature normalization methods balance modality contributions by normalizing modality-specific representations and classifier weights~\cite{xu2023mmcosine}, while training scheduling adjusts the learning order or pace of each modality~\cite{zhou2023intra,yao2022modality}.
Modality-dropout methods randomly remove modality channels during training to reduce cross-modal co-adaptation and improve robustness to missing inputs~\cite{neverova2015moddrop}.
Gradient modulation methods instead directly intervene in modality optimization: OGM suppresses dominant-modality gradients according to cross-modal discrepancies in discriminative capability~\cite{peng2022balanced}, AGM adaptively modulates modality gradients across different fusion strategies~\cite{li2023boosting}, and RGM further adjusts both gradient magnitude and direction~\cite{gao2026reconcile}.
In addition, PMR strengthens under-optimized modality representations through prototype-based constraints~\cite{fan2023pmr}.
Although these methods alleviate modality imbalance, they primarily rely on external correction at the loss, gradient, or representation level and do not directly break the self-reinforcing loop between attention allocation and visual representation learning.
Unlike generic modality dropout, \model\ targets the identified early-dominant structured modality and couples its masking with gate-bypassing knowledge prediction and ranking supervision. This design sustains visual learning without gradient monitoring or gradient rescaling.

\begin{figure*}[h]
\centering
\includegraphics[width=\textwidth]{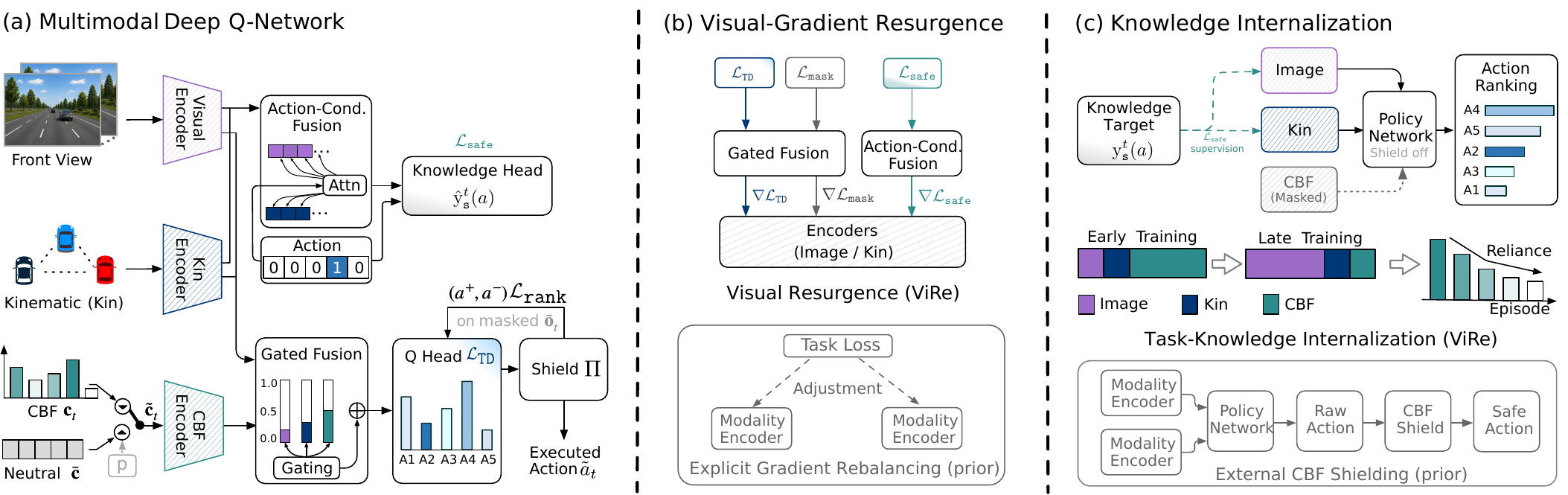}
\caption{Overview of \model.
(a) \textit{Multimodal Deep Q-Network}: Gated Fusion integrates visual, kinematic, and action-wise control barrier function (CBF) features for action-value prediction, while a CBF-free Knowledge Head, DMM, and Ranking Supervision jointly transfer task-relevant safety knowledge to the visual--kinematic pathway and reduce reliance on the dominant CBF modality.
(b) \textit{Visual-Gradient Resurgence}: the knowledge-prediction error provides a gate-bypassing gradient, while DMM shifts attention toward vision; this combination prevents visual-gradient dormancy and sustains visual-encoder learning without explicit gradient rebalancing.
(c) \textit{Knowledge Internalization}: when the CBF input is masked and the runtime shield is disabled, the perceptual representations retain task-relevant knowledge and preserve a substantial fraction of the full-input policy's action preferences.}
\label{fig:framework}
\end{figure*}

\textbf{Safe Reinforcement Learning (RL) with Control Barrier Functions (CBFs).}
CBFs characterize safe sets and provide conditions for forward invariance~\cite{ames2016control,ames2019control}.
In safe RL, CBFs are commonly used as runtime shields that correct unsafe actions~\cite{cheng2023safe, cheng2019end} or incorporated into policy optimization, actor--critic learning, and model-based RL~\cite{marvi2021safe,zhao2023stable,ma2021model}.
Robey et al. learn neural CBFs from expert demonstrations~\cite{robey2020learning}.
CBF-RL further applies CBF-based safety filtering during training, enabling the learned policy to internalize safety constraints and operate without an online safety filter at deployment~\cite{yang2025cbf}.
In contrast, we focus on optimization dynamics arising when CBF-derived information serves as an early-dominant structured modality, and investigate how task-relevant knowledge from this modality can support sustained visual learning and be retained by the perceptual representations after CBF removal.

\section{Preliminaries}
\subsection{Control Barrier Functions and Action Shielding}
\label{sec:prelim_cbf}
Let $h:\mathbb{R}^n\to\mathbb{R}$ be a differentiable CBF defining the safe set $\mathcal{S}:=\{x\in\mathbb{R}^n\mid h(x)\ge 0\}$. 
For any $x_t\in\mathcal{S}$, applying an action $a$ satisfying
\begin{equation}
\Delta h(x_t,a)+\alpha\,h(x_t)\ge 0,
\label{eq:cbf_condition}
\end{equation}
ensures $x_{t+1}\in\mathcal{S}$, so enforcing it at each step renders
$\mathcal{S}$ forward invariant. Here,
$\Delta h(x_t,a):=h(x_{t+1})-h(x_t)$ and $\alpha\in(0,1]$ controls
the permitted margin decay~\cite{ames2016control,agrawal2017discrete}.

\textbf{Action-wise safety scores.}
For each action $a\in\mathcal{A}$, let $\mathcal{J}(x_t,a)$ (nonempty) index the leader--follower constraints in the current and target lanes, with a barrier $h_j$ for each $j\in\mathcal{J}(x_t,a)$. 
We define the worst-case one-step margin as
\begin{equation}
\psi(x_t,a):=\min_{j\in\mathcal{J}(x_t,a)}
\bigl[\Delta h_j(x_t,a)+\alpha h_j(x_t)\bigr],
\label{eq:per_action_cbf}
\end{equation}
where $\Delta h_j(x_t,a)$ is the predicted one-step change under action $a$. Thus $\psi(x_t,a)\ge 0$ indicates that all considered constraints hold, while lower values indicate greater risk. Because these changes are predicted, $\psi$ is a graded safety score rather than a formal certificate.

\textbf{Safety shield.}
The safety stack $\Pi$ selects actions using the admissible set
$\mathcal{A}_t^\delta=\{a\in\mathcal{A}:\psi(x_t,a)\ge\delta\}$,
where $\delta$ is the shield's admissibility threshold.
The greedy selection is
\begin{equation}
a'_t=
\begin{cases}
\displaystyle\arg\max_{a\in\mathcal{A}_t^\delta}
Q_\theta(\bm{o}_t,a), & \mathcal{A}_t^\delta\ne\varnothing,\\
\displaystyle\arg\max_{a\in\mathcal{A}}\psi(x_t,a),
& \mathcal{A}_t^\delta=\varnothing.
\end{cases}
\label{eq:shield_operator}
\end{equation}
During training, if the admissible set is nonempty, $a'_t$ is
replaced by a uniformly sampled admissible action with probability
$\epsilon$. Runtime guards may then modify the selected action
to produce the executed action $\tilde a_t$.

\subsection{Problem Formulation}
\label{sec:problem}
We study CBF-shielded highway driving with a dominant safety signal. 
At each step $t$, the agent observes $\bm{o}_t=(\bm{v}_t,\bm{k}_t,\bm{c}_t)$---not the full traffic state $x_t$---and proposes an action $a_t\in\mathcal{A}=\{\texttt{LANE\_LEFT},\texttt{IDLE},\texttt{LANE\_RIGHT},\texttt{FASTER},\texttt{SLOWER}\}$, where $\bm{v}_t\in\mathbb{R}^{N_f\times H_v\times W_v}$ stacks the latest $N_f$ front-view frames, $\bm{k}_t\in\mathbb{R}^{N\times d_k}$ encodes the ego and up to $N-1$ surrounding vehicles, and $\bm{c}_t:=\bigl[\psi(x_t,a)\bigr]_{a\in\mathcal{A}}\in\mathbb{R}^{|\mathcal{A}|}$ collects the action-wise CBF scores.
We learn an action-value network $Q_\theta$ whose policy $\pi_\theta(\bm{o}_t):=\operatorname*{arg\,max}_{a\in\mathcal{A}}Q_\theta(\bm{o}_t,a)$ maximizes the discounted return under shielded execution:
\begin{equation}
    \max_{\theta}\;
    \mathbb{E}_{\pi_\theta,\,\Pi}
    \Big[\sum_{t=0}^{\infty}\gamma^{t}\, r_t\Big],
    \label{eq:shielded_objective}
\end{equation}
where the expectation is over trajectories induced by the policy $\pi_\theta$ and the safety stack $\Pi$, $r_t$ is the per-step reward, and $\gamma\in(0,1)$ is the discount factor.



\section{Methodology}
\subsection{Overview}
\label{sec:overview}
In the CBF-shielded multimodal policy, the structured CBF input receives dominant attention early in training, progressively weakening the task gradients reaching the visual encoder (Sec.~\ref{sec:suppression}). As shown in Fig.~\ref{fig:framework}, \model\ is organized into three parts:
(a) \textit{Multimodal Deep Q-Network}: the Visual, Kin, and CBF Encoders produce modality-specific features, which Gated Fusion combines for action-value prediction through the Q Head. A Knowledge Head predicts hindsight safety targets from visual--kinematic features without accessing the CBF input, while DMM and Ranking Supervision reduce the Q Head's reliance on the CBF modality;
(b) \textit{Visual-Gradient Resurgence}: the safety-prediction loss supplies gate-bypassing gradients to the visual encoder, while masked training reallocates attention toward vision, thereby preventing visual-gradient dormancy and sustaining visual-encoder learning without explicit gradient rebalancing;
(c) \textit{Knowledge Internalization}: the actively trained perceptual representations retain task-relevant knowledge from the CBF modality, helping the policy preserve a substantial fraction of its full-input action preferences when the CBF input and runtime shield are unavailable at deployment.

\subsection{Self-Reinforcing Gradient Suppression}
\label{sec:suppression}
In multimodal training, the modality that first yields usable information dominates attention early, leaving the others undertrained and amplifying the imbalance. We trace this amplification to gradient attenuation in Gated Fusion.

\begin{figure*}[t]
\centering
\includegraphics[width=0.99\textwidth]{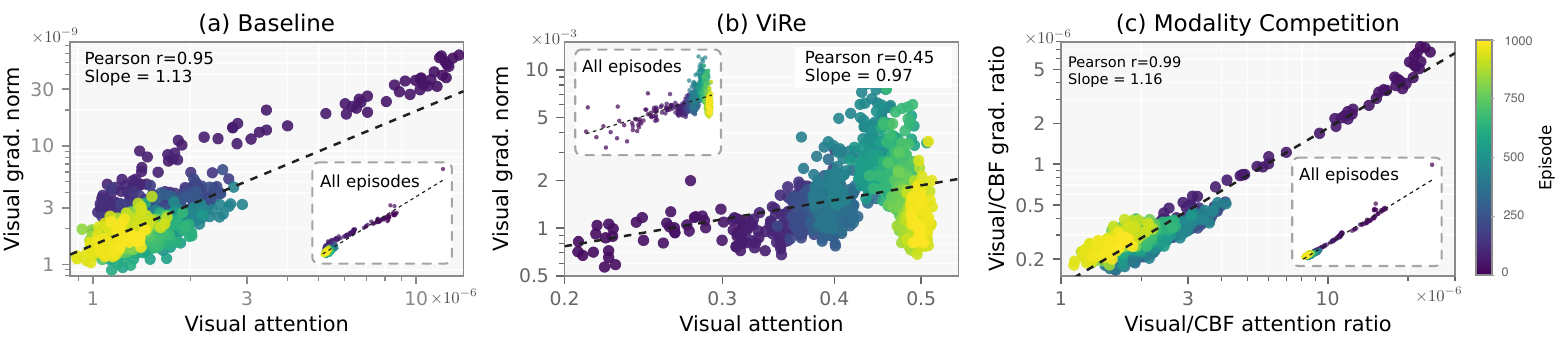}
\caption{Visual attention--gradient dynamics and modality competition
during $1000$-episode training. Points denote recorded episodes colored
by training progress. Main panels are zoomed; insets show full ranges;
fits and statistics use all recorded episodes in log--log space.
(a) Baseline visual attention and gradients jointly decline
toward dormancy (Pearson correlation $0.95$).
(b) \model\ shifts both upward, indicating visual-gradient
resurgence.
(c) Baseline visual-to-CBF attention and gradient ratios
decline together, indicating growing CBF dominance.}
\label{fig:suppression}
\end{figure*}

\textbf{Gated Fusion.}
Let the $M$ modalities of $\bm{o}_t$ be indexed by $j\in\{1,\ldots,M\}$, with modality $j$ embedded as $\bm{e}_j\in\mathbb{R}^{d_j}$ by an encoder with parameters $\theta_j$.
The gate assigns scalar weights:
\begin{equation}
w_j=
\frac{\exp\big(f_j(\bm{e}_j)/\tau\big)}
{\sum_{j'=1}^{M}\exp\big(f_{j'}(\bm{e}_{j'})/\tau\big)},
\label{eq:fusion}
\end{equation}
where $f_j(\cdot)$ is the modality-specific scoring function and $\tau>0$ is the temperature.
The weighted embeddings are then concatenated and mapped to the fused representation:
\begin{equation}
\bm{z}= \texttt{MLP}_{\texttt{Fuse}}
\big([\,w_1\bm{e}_1;\ldots;w_M\bm{e}_M\,]\big),
\label{eq:fused_representation}
\end{equation}
where $\texttt{MLP}_{\texttt{Fuse}}(\cdot)$ maps the concatenated embeddings to the representation consumed by the Q Head.
In our setting, the modality indices correspond to $\{\texttt{img},\texttt{kin},\texttt{cbf}\}$.

\textbf{Attention gates both gradient paths.}
For a downstream loss $\mathcal{L}$ computed from $\bm{z}$, let $\bm{u}_j:=w_j\bm{e}_j$ denote the $j$th gated block entering $\texttt{MLP}_{\texttt{Fuse}}$, and let $\bar{\bm{g}}_j:=\nabla_{\bm{u}_j}\mathcal{L}$ denote its gradient.
Since $\bm{e}_j$ affects $\mathcal{L}$ directly through its gated block $\bm{u}_j$ and indirectly through all gate weights, the chain rule gives
\begin{equation}
\nabla_{\bm{e}_j}\mathcal{L} = w_j\bar{\bm{g}}_j +\sum_{j'=1}^{M}
\frac{\partial\mathcal{L}}{\partial w_{j'}}\,
\nabla_{\bm{e}_j}w_{j'}.
\label{eq:fusion_chain}
\end{equation}
The two factors are $\partial\mathcal{L}/\partial w_{j'} =\bar{\bm{g}}_{j'}^{\top}\bm{e}_{j'}$
and, from the softmax with temperature $\tau$,
\begin{equation}
\nabla_{\bm{e}_j}w_{j'} =
\frac{1}{\tau}\,
w_{j'}\big(\mathbb{I}[j'=j]-w_j\big)\,
\nabla_{\bm{e}_j}f_j(\bm{e}_j),
\label{eq:softmax_jacobian}
\end{equation}
where $\mathbb{I}[j'=j]$ equals $1$ if $j'=j$ and $0$ otherwise. 
Substituting into Eq.~\eqref{eq:fusion_chain} and collecting terms gives
\begin{equation}
\begin{aligned}
\sum_{j'=1}^{M}
\frac{\partial\mathcal{L}}{\partial w_{j'}}
\nabla_{\bm{e}_j}w_{j'} &=
\frac{w_j}{\tau}
\Bigg[
\bar{\bm{g}}_j^{\top}\bm{e}_j \\
&\quad-
\sum_{j'=1}^{M}
w_{j'}\bar{\bm{g}}_{j'}^{\top}\bm{e}_{j'}
\Bigg]
\nabla_{\bm{e}_j}f_j(\bm{e}_j).
\end{aligned}
\label{eq:fusion_collect}
\end{equation}
Therefore, the exact gradient is 
\begin{equation}
\begin{aligned}
\nabla_{\bm{e}_j}\mathcal{L} =
w_j\Bigg[
\bar{\bm{g}}_j
+\frac{1}{\tau}
\Bigg(
\bar{\bm{g}}_j^{\top}\bm{e}_j - \sum_{j'=1}^{M}
w_{j'}\bar{\bm{g}}_{j'}^{\top}\bm{e}_{j'}
\Bigg)
\nabla_{\bm{e}_j}f_j(\bm{e}_j)
\Bigg],
\end{aligned}
\label{eq:gated_gradient}
\end{equation}
and the encoder gradient $\nabla_{\theta_j}\mathcal{L}=(\partial\bm{e}_j/\partial\theta_j)^{\!\top}\nabla_{\bm{e}_j}\mathcal{L}$ inherits the same factor. 

Both paths thus share the explicit factor $w_j$.  
Suppose $\|\bar{\bm{g}}_{j'}\|\le B_g$, $\|\bm{e}_{j'}\|\le B_e$, and
$\|\nabla_{\bm{e}_j}f_j(\bm{e}_j)\|\le B_f$ for all modalities.
Because $|\bar{\bm{g}}_{j'}^{\top}\bm{e}_{j'}| \le \|\bar{\bm{g}}_{j'}\|\,\|\bm{e}_{j'}\| \le B_gB_e$
and $\sum_{j'=1}^{M}w_{j'}=1$, the scalar term in parentheses in Eq.~\eqref{eq:gated_gradient} is bounded
by $2B_gB_e$. Consequently,
\begin{equation}
\|\nabla_{\bm{e}_j}\mathcal{L}\|
\le w_j\left( B_g+\frac{2B_gB_eB_f}{\tau} \right),
\end{equation}
showing that the gate attenuates the gradient as $w_j\to0$.
If, in addition, the encoder Jacobian remains bounded, then $\|\nabla_{\theta_j}\mathcal{L}\|_2=O(w_j)$ as $w_j\to0$.
A modality with $w_j\ll1$ receives strongly attenuated task gradients, which can slow its representation learning.
This attenuation motivates a gate-bypassing signal that remains effective when $w_j$ is small.

\textbf{The self-reinforcing loop.}
Modalities do not form useful representations at the same rate. One that yields task-relevant features earlier receives a larger attention weight and therefore experiences less multiplicative gradient attenuation in Eq.~\eqref{eq:gated_gradient}. 
Because the weights sum to one, this gain reduces the attention available to the other modalities.
This competition is visible in Fig.~\ref{fig:suppression}(c), where the visual-to-CBF attention and encoder-gradient ratios decrease together over training.
The resulting  feedback can be summarized schematically as
\begin{equation}
\begin{gathered}
w_j^{(k)}
{\scriptstyle\Uparrow}{\scriptstyle(}{\scriptstyle\Downarrow}{\scriptstyle)}
\!\rightarrow\!
\big\|\nabla_{\theta_j}\mathcal{L}^{(k)}\big\|_2
{\scriptstyle\Uparrow}{\scriptstyle(}{\scriptstyle\Downarrow}{\scriptstyle)}
\!\rightarrow\!
f_j\big(\bm{e}_j^{(k+1)}\big)
{\scriptstyle\Uparrow}{\scriptstyle(}{\scriptstyle\Downarrow}{\scriptstyle)}
\!\rightarrow\!
w_j^{(k+1)}
{\scriptstyle\Uparrow}{\scriptstyle(}{\scriptstyle\Downarrow}{\scriptstyle)}.
\end{gathered}
\label{eq:loop}
\end{equation}
Here, $k$ indexes training iterations,
${\scriptstyle\Uparrow}{\scriptstyle(}{\scriptstyle\Downarrow}{\scriptstyle)}$
denotes an increase (decrease), and $\rightarrow$ denotes only
a qualitative feedback tendency, not a deterministic implication.
Higher attention can accelerate representation learning and further reinforce attention, whereas a suppressed modality may follow the reverse trend. In our setting, this asymmetry strongly favors the CBF modality: low-dimensional and informative from the first episodes, it dominates the gate early in training, whereas the visual modality must learn from raw pixels and is driven into a low-attention regime. 
Fig.~\ref{fig:suppression}(a) traces its per-episode trajectory in the attention--gradient plane, descending along a tight log--log line (Pearson correlation: $0.95$) toward gradient dormancy, consistent with the multiplicative attenuation in Eq.~\eqref{eq:gated_gradient}.
By contrast, Fig.~\ref{fig:suppression}(b) shows that \model\ disrupts this feedback, sustaining visual attention and visual-encoder gradients throughout training.

\subsection{Knowledge Internalization at the Representation Level}
\label{sec:representation}
Task-relevant knowledge remains concentrated in the dominant CBF input and the shield's interventions.
We promote internalization from an implicit desideratum to an explicit training objective, beginning with what that objective requires.

\textbf{Knowledge internalization.}
Let $\bar{\bm{c}}$ denote a CBF input carrying no action-discriminative information and $\bar{\bm{o}}_t=(\bm{v}_t,\bm{k}_t,\bar{\bm{c}})$ the masked observation. An action pair $(a^{+},a^{-})$ is safety-separated at $x_t$ if $\psi(x_t,a^{+})\ge\delta>\psi(x_t,a^{-})$. We say $Q_\theta$ internalizes CBF-derived knowledge if $Q_\theta(\bar{\bm{o}}_t,a^{+})\ge Q_\theta(\bar{\bm{o}}_t,a^{-})$ for every safety-separated pair, i.e., the safe-versus-unsafe ordering survives without access to the dominant input. 
We treat this as a desideratum, not a guarantee: the ranking loss approximates it using shield-recorded preference pairs.
It splits into two requirements: the perceptual features must contain task-relevant knowledge, and the Q Head must use it without the dominant CBF modality.

\textbf{Knowledge Head.}
Given embeddings $\bm{e}_{\texttt{img}}$ and $\bm{e}_{\texttt{kin}}$, it predicts an action-conditioned future-risk target,
\begin{equation}
    \hat{\mathrm{y}}_{\texttt{s}}^{t}(a)
    =\varphi_{\texttt{s}}\big(\bm{e}_{\texttt{img}},\bm{e}_{\texttt{kin}},a\big)\in(0,1),
    \label{eq:safe_pred}
\end{equation}
through its own action-conditioned attention over the two perceptual modalities followed by a sigmoid output. 
Two properties matter here: the Knowledge Head takes no CBF input and branches from the perceptual embeddings before the Gated Fusion defined by Eqs.~\eqref{eq:fusion} and
\eqref{eq:fused_representation}.
The training target combines hindsight CBF information~\cite{lopez2015unifying} with a state-dependent risk score.
\begin{equation}
\begin{aligned}
\mathrm{y}_{\texttt{cbf}}^t(a)
&= \kappa_1\,\rho_1\bigl(\psi(x_t,a)-\psi_{\min}^{t}(a)\bigr)\\
&\quad + \kappa_2\,\rho_2\bigl([-\psi_{\min}^{t}(a)]_+\bigr),\\
\mathrm{y}_{\texttt{s}}^t(a)
&= \mathcal{P}_{[y_{\min},y_{\max}]}
   \bigl(\max\{\mathrm{y}_{\texttt{cbf}}^t(a),
               \kappa_{\texttt{kin}}\,\rho_{\texttt{kin}}^t\}\bigr).
\end{aligned}
\label{eq:safe_target}
\end{equation}
Here, $[u]_+=\max\{0,u\}$, $\kappa_{\texttt{kin}}$ weights the state-dependent risk score, and $y_{\min}$ and $y_{\max}$ are the lower and upper target bounds.
The lowest margin over the available horizon $H_t\le H$ is $\psi_{\min}^{t}(a)=\min_{1\le k\le H_t}\psi(x_{t+k},a)$. For $i\in\{1,2\}$, we use $\rho_i(u)=\sigma\!\left(
\mathcal{P}_{[-z_{\max},z_{\max}]}((u-\mu_i)/s_i)\right)$,
where $\sigma$ is the logistic sigmoid and $\mathcal{P}_{[L,U]}(z)=\min\{U,\max\{L,z\}\}$ is projection onto $[L,U]$.
The weights satisfy $\kappa_1,\kappa_2\ge0$ and $\kappa_1+\kappa_2=1$. The state-dependent score $\rho_{\texttt{kin}}^t$ combines time to collision, front-vehicle spacing, closing speed, and a dead-end indicator.
The first  CBF term measures the margin drop, and the second the shortfall below zero.
The head is trained by binary cross-entropy at the executed action,
$\mathcal{L}_{\texttt{safe}}=\texttt{BCE}\big(\hat{\mathrm{y}}_{\texttt{s}}^{t}(\tilde{a}_t),\,\mathrm{y}_{\texttt{s}}^{t}(\tilde{a}_t)\big)$,
which encourages the perceptual features to encode risk-relevant structure and satisfies the first requirement.

\textbf{Action-Conditioned Fusion.}
The head computes its own action-conditioned weights over the two perceptual modalities,
\begin{equation}
\big(
\tilde{w}^{\texttt{(s)}}_{\texttt{img}},
\tilde{w}^{\texttt{(s)}}_{\texttt{kin}}
\big) =
\mathrm{softmax}\big(
\texttt{MLP}_{\texttt{Attn}}
([\bm{e}_{\texttt{img}};
  \bm{e}_{\texttt{kin}};a])
\big),
\label{eq:app_head_attn}
\end{equation}
with the action $a$ one-hot encoded, and applies a floor $\eta\in(0,1/2)$ so that neither modality can be switched off entirely,
\begin{equation}
w^{\texttt{(s)}}_j=\eta+(1-2\eta)\,\tilde{w}^{\texttt{(s)}}_j
\;\in\;[\eta,\,1-\eta].
\label{eq:app_floor}
\end{equation}
Let $\bm{u}^{\texttt{(s)}}_j :=w^{\texttt{(s)}}_j\bm{e}_j$
denote the gated block of perceptual modality $j$. 
The two gated blocks are fused as
\begin{equation}
\bm{z}_{\texttt{s}} = \texttt{MLP}_{\texttt{Fuse}}^{\texttt{(s)}}
\big(
[\bm{u}^{\texttt{(s)}}_{\texttt{img}};
 \bm{u}^{\texttt{(s)}}_{\texttt{kin}}]
\big).
\label{eq:knowledge_fusion}
\end{equation}
The fused representation is then combined with the one-hot action and mapped to the future-risk prediction:
\begin{equation}
\hat{\mathrm{y}}^{t}_{\texttt{s}}(a) =
\sigma\!\left(
\texttt{MLP}_{\texttt{Pred}}
\big([\bm{z}_{\texttt{s}};a]\big)
\right).
\label{eq:knowledge_head_forward}
\end{equation}
Unlike Gated Fusion, the Knowledge Head's attention excludes the early-dominant CBF modality and is driven by a direct per-action target; the floor ensures $w_j^{\texttt{(s)}}\ge\eta$, preventing either perceptual branch from being switched off entirely.

\textbf{Knowledge Target.}
Two properties of Eq.~\eqref{eq:safe_target} are worth making explicit. First, the target is defined per candidate action: $\psi_{\min}^{t}(a)$ tracks the margin of the same action $a$ over the horizon, so the CBF terms can distinguish actions at the same state.
Second, the two CBF terms are complementary---the first is relative, measuring how far the margin falls from its current value, and the second absolute, measuring the shortfall of the minimum margin below zero. A purely relative target would treat a small drop near the boundary as benign; a purely absolute one would ignore deterioration while the margin remains nonnegative. 
The maps $\rho_1$ and $\rho_2$ rescale both inputs to the same range before mixing, and the mixing weights are fixed throughout training.
Targets are computed and stored with the transition once $H$ future steps have been observed or the episode terminates, so the head requires no additional interaction. For transitions closer than $H$
steps to termination, the minimum is taken over the available steps.

\subsection{Knowledge Internalization at the Decision Level}
\label{sec:decision}
Internalizing task-relevant knowledge in the perceptual representations alone is insufficient: while the dominant CBF input $\bm{c}_t$ is present during training, the Q Head may keep routing its decisions through this shortcut. Two mechanisms counter this reliance.

\textbf{Dominant-Modality Masking (DMM).}
We implement this mechanism as a targeted, input-level variant of modality dropout applied specifically to the early-dominant CBF modality~\cite{neverova2015moddrop}.
During training, the entire action-wise CBF vector of each sample is independently replaced with the neutral vector $\bar{\bm{c}}$ according to a Bernoulli mask:
\begin{equation}
    \tilde{\bm{c}}_t=(1-b_t)\,\bm{c}_t+b_t\,\bar{\bm{c}},
    \quad b_t\sim\mathrm{Bernoulli}(p).
    \label{eq:cbf_dropout}
\end{equation}

We denote the resulting perturbed observation by $\tilde{\bm{o}}_t=(\bm{v}_t,\bm{k}_t,\tilde{\bm{c}}_t)$, which equals $\bm{o}_t$ when $b_t=0$ and $\bar{\bm{o}}_t$ when $b_t=1$.
The fill value matters: since zero marks the boundary of the one-step
CBF condition, an all-zero input is interpreted as ``every action sits at the safety boundary,'' potentially biasing the policy toward braking when the channel is masked, whereas $\bar{\bm{c}}$ is uninformative about actions without being alarming. 
DMM reshapes the current-input training distribution into a mixture of full and masked observations: each sample is masked with probability $p$, exposing
 $Q_\theta(\tilde{\bm{o}}_t,\tilde{a}_t)$ to missing-CBF input at deployment while retaining the full-input bootstrap from
$\bm{o}_{t+1}$ in Eq.~\eqref{eq:td_target}.

\textbf{Ranking Supervision.}
Shield interventions provide action-preference pairs: whenever a proposal is replaced, the rejected action $a^{-}$ satisfies $\psi(x_t,a^{-})<\delta$, while the executed fallback $a^{+}$ maximizes $\psi(x_t,\cdot)$. Thus, $a^{+}$ is the shield-preferred action, although it may remain below $\delta$ when no feasible action exists; both actions are recorded in the replay buffer.
Notably, $a^{-}$ is not executed at that transition and therefore receives no direct temporal-difference target.
We therefore impose a margin ranking loss on the masked observation over the pairs~\cite{hester2018deep}:
\begin{equation}
    \mathcal{L}_{\texttt{rank}}
    =\big[\,m-\big(Q_\theta(\bar{\bm{o}}_t,a^{+})
    -Q_\theta(\bar{\bm{o}}_t,a^{-})\big)\big]_{+},
    \label{eq:rank_loss}
\end{equation}
where $m>0$ is a fixed margin and $[\,\cdot\,]_{+}=\max(0,\cdot)$. 
DMM creates the masked condition, while the ranking loss enforces shield-derived action ordering with a margin; together, they meet the second requirement.

\textbf{Neutral vector.}
The CBF modality is a $5$-dimensional vector of action-wise CBF scores
defined in Eq.~\eqref{eq:per_action_cbf}. A masked input must be uninformative about the ordering of actions without itself reading as an alarm. We therefore use a constant fill $\bar{\bm{c}}=\bar{c}\cdot\bm{1}_5$: identical across actions, hence action-indiscriminative, and above the boundary, so masking does not systematically bias the policy toward braking. The two natural alternatives each fail one of these properties---an all-zero fill is action-indiscriminative but reads as every action sitting at the boundary, and a resampled random fill is uninformative in expectation but injects spurious action-level differences into individual samples.

\textbf{Intervention pair collection.}
Whenever the shield replaces a proposed action, the transition is stored with the additional fields $(a^{+},a^{-})$, where $a^{+}$ is the executed action and $a^{-}$ the rejected proposal; transitions without intervention carry a null flag. The ranking loss of Eq.~\eqref{eq:rank_loss} is evaluated only on the flagged transitions within each sampled minibatch, so it needs neither a separate buffer nor an extra sampling pass, and its effective batch size equals the number of flagged transitions in each sampled minibatch.
Pairs are recorded independently of the episode outcome.

\subsection{Visual-Gradient Resurgence}
\label{sec:resurgence}
As $w_j$ approaches zero, Eqs.~\eqref{eq:fusion}--\eqref{eq:loop} increasingly attenuate the task gradient through Gated Fusion, making recovery difficult. The preceding mechanisms provide two complementary recovery paths without explicitly monitoring or rescaling modality gradients. Under the training objective defined below, the expected gradient reaching encoder $j\in\{\texttt{img},\texttt{kin}\}$ decomposes as
\begin{equation}
\begin{aligned}
\nabla_{\theta_j}\mathcal{L} ={}&(1-p)
\underbrace{
\nabla_{\theta_j}\mathcal{L}_{\texttt{TD}}
\big|_{b_t=0}
}_{\text{gated: }w_j\bm{\nu}_j}
+\lambda_{\texttt{safe}}
\underbrace{\nabla_{\theta_j}\mathcal{L}_{\texttt{safe}}}_{\text{bypass}}\\
&+\underbrace{
p\nabla_{\theta_j}\mathcal{L}_{\texttt{TD}}\big|_{b_t=1}
+\lambda_{\texttt{rank}}
\nabla_{\theta_j}\mathcal{L}_{\texttt{rank}}
}_{\nabla_{\theta_j}\mathcal{L}_{\texttt{mask}}},
\end{aligned}
\label{eq:grad_decomp}
\end{equation}
where $\bm{\nu}_j$ collects the remaining bounded factors after extracting the explicit factor $w_j$ in
Eq.~\eqref{eq:gated_gradient}, and $\mathcal{L}_{\texttt{mask}}:=p\mathcal{L}_{\texttt{TD}}\big|_{b_t=1}+\lambda_{\texttt{rank}}\mathcal{L}_{\texttt{rank}}$ collects the losses evaluated on the masked observation $\bar{\bm{o}}_t$.
The first and third terms pass through Gated Fusion; only $\mathcal{L}_{\texttt{safe}}$ bypasses it.

\textbf{Gate bypass.}
Because the Knowledge Head branches from $\bm{e}_{\texttt{img}}$ and $\bm{e}_{\texttt{kin}}$ before Gated Fusion and uses Action-Conditioned Fusion, its loss reaches the encoders without being multiplied by the Gated Fusion weight. 
Let $ \zeta_t(a):= \texttt{MLP}_{\texttt{Pred}} \big([\bm{z}_{\texttt{s}};a]\big)$
denote the pre-sigmoid logit in Eq.~\eqref{eq:knowledge_head_forward}.
For the binary cross-entropy $\mathcal{L}_{\texttt{safe}}$, the logit derivative reduces to the prediction error, $\partial\mathcal{L}_{\texttt{safe}}/\partial\zeta_t(a) =\hat{\mathrm{y}}^{t}_{\texttt{s}}(a)-\mathrm{y}^{t}_{\texttt{s}}(a)=\xi_t(a)$.
For each perceptual modality $j$, let $\bm{q}^{\texttt{(s)}}_j :=\nabla_{\bm{u}^{\texttt{(s)}}_j}\zeta_t(a)$
denote the logit gradient reaching its gated block.
\begin{equation}
\begin{aligned}
\nabla_{\bm{e}_j}\mathcal{L}_{\texttt{safe}}
=\xi_t(a)\Big[
&w^{\texttt{(s)}}_j\bm{q}^{\texttt{(s)}}_j\\
&+\sum_{i \in\{\texttt{img},\texttt{kin}\}}
\big(
\bm{e}_{i}^{\top}\bm{q}^{\texttt{(s)}}_{i}
\big)
\nabla_{\bm{e}_j}w^{\texttt{(s)}}_{i}
\Big].
\end{aligned}
\label{eq:bypass_gradient}
\end{equation}
Eq.~\eqref{eq:bypass_gradient} mirrors Eq.~\eqref{eq:gated_gradient} but contains no Gated Fusion factor $w_j$: its direct term is weighted by $w^{\texttt{(s)}}_j\in[\eta,1-\eta]$, and the prediction error $\xi_t(a)$ drives the entire gradient.

\textbf{Gate reallocation.}
DMM and Ranking Supervision act through Gated Fusion. On masked samples the CBF embedding $\bar{\bm{e}}_{\texttt{cbf}}$ is computed from the constant $\bar{\bm{c}}$ and carries no state-dependent information, so any state-dependent structure needed to reduce $\mathcal{L}_{\texttt{mask}}$ must enter $\bm{z}$ through $\bm{e}_{\texttt{img}}$ or $\bm{e}_{\texttt{kin}}$: 
this encourages Gated Fusion to reallocate attention toward the perceptual modalities. On masked TD samples, the network cannot exploit state-dependent information from the CBF modality.
The CBF Encoder is frozen during the masked pass, so no ranking gradient reaches it.

\textbf{Reversing the loop.}
For the unmasked TD term in Eq.~\eqref{eq:grad_decomp}, taking $w_j\to0$ gives
\begin{equation}
\nabla_{\theta_j}\mathcal{L}_{\texttt{TD}}
\big|_{b_t=0}
=
w_j\bm{\nu}_j
\rightarrow\bm{0}
\quad\text{as}\quad
w_j\rightarrow0.
\end{equation}
Thus, the collapse of the unmasked attention weight alone does not force the total encoder gradient to vanish.
The gate-bypassing gradient and the masked-reallocation path
can sustain updates to the perceptual encoders and make recovery
of the gated pathway possible.
If the resulting representations increase modality $j$'s attention score relative to the other modalities, its attention weight may rise, allowing the gated TD gradient to recover.
The suppression loop of Eq.~\eqref{eq:loop} can therefore run in reverse: the same coupling that drove the collapse can amplify the recovery. We call this \textit{visual-gradient resurgence}; it emerges from the knowledge-internalization objectives without continual imbalance monitoring, direct gradient rescaling, or a hand-designed training schedule.

\subsection{Training Objective}
\label{sec:objective}
For each shielded transition, the temporal-difference update uses the executed action $\tilde{a}_t$ and the corresponding reward and next observation. The loss is
\begin{equation}
\mathcal{L}_{\texttt{TD}} =
\mathbb{E}\!\left[
\ell\!\left(
Q_{\theta}(\tilde{\bm{o}}_t,\tilde{a}_t)
-\mathrm{y}_{\texttt{TD}}^{t}
\right)
\right],
\label{eq:td_loss}
\end{equation}
where $\ell$ denotes the Huber loss. Following Double DQN~\cite{van2016deep}, the target is
\begin{equation}
\mathrm{y}_{\texttt{TD}}^{t} = r_t+\gamma(1-\mathbb{I}_t)Q_{\bar{\theta}}\!\left(
\bm{o}_{t+1},
\operatorname*{arg\,max}_{a'}
Q_{\theta}(\bm{o}_{t+1},a')
\right),
\label{eq:td_target}
\end{equation}
where $\bar{\theta}$ denotes the periodically updated target-network parameters, and $\mathbb{I}_t\in\{0,1\}$ indicates whether the transition terminates the episode.
Accordingly, samples with $b_t=0$ contribute to the full-input gated path, whereas those with $b_t=1$ contribute to the masked reallocation path described in Sec.~\ref{sec:resurgence}.
The total loss is
\begin{equation}
\mathcal{L}
=\mathcal{L}_{\texttt{TD}}
+\lambda_{\texttt{safe}}\,\mathcal{L}_{\texttt{safe}}
+\lambda_{\texttt{rank}}\,\mathcal{L}_{\texttt{rank}},
\label{eq:total_loss}
\end{equation}
where $\lambda_{\texttt{safe}}$ and $\lambda_{\texttt{rank}}$ are fixed loss weights.

\begin{algorithm}[H]
\caption{Replay-Based Minibatch Updates of \model}
\label{alg:training}
\small
\renewcommand{\algorithmicrequire}{\textbf{Input:}}
\renewcommand{\algorithmicensure}{\textbf{Output:}}
\renewcommand{\algorithmiccomment}[1]{\hfill$\triangleright$\ #1}
\begin{algorithmic}[1]
\REQUIRE Shielded replay data $\mathcal{D}$ with stored hindsight targets $\mathrm{y}_{\texttt{s}}^t(\tilde a_t)$, neutral vector
$\bar{\bm{c}}$, masking probability $p$, ranking margin $m$, and loss weights $\lambda_{\texttt{safe}},\lambda_{\texttt{rank}}$
\ENSURE Trained action-value network $Q_\theta$

\STATE Initialize $Q_\theta$, $\varphi_{\texttt{s}}$, and Target Network $Q_{\bar{\theta}}\gets Q_\theta$


\FOR{each minibatch sampled from $\mathcal{D}$}
  \STATE $b_t,\tilde{\bm{o}}_t \gets$ Eq.~\eqref{eq:cbf_dropout}  \COMMENT{Dominant-modality masking}

    \STATE $\mathrm{y}_{\texttt{TD}}^t, \mathcal{L}_{\texttt{TD}}
    \gets$ Eqs.~\eqref{eq:td_target}, \eqref{eq:td_loss}

    \STATE $\hat{\mathrm{y}}_{\texttt{s}}^t(\tilde a_t)
    \gets\varphi_{\texttt{s}} (\bm{e}_{\texttt{img}}^t,\bm{e}_{\texttt{kin}}^t,\tilde a_t)$

   \STATE $\mathcal{L}_{\texttt{safe}} \gets\texttt{BCE}\!\left(
    \hat{\mathrm{y}}_{\texttt{s}}^t(\tilde a_t),
    \mathrm{y}_{\texttt{s}}^t(\tilde a_t)
    \right)$
    \COMMENT{Gate bypass}

    \STATE $\mathcal{L}_{\texttt{rank}} \gets$ Eq.~\eqref{eq:rank_loss}
    \COMMENT{Ranking supervision}

    \STATE $\mathcal{L}\gets$ Eq.~\eqref{eq:total_loss}

     \STATE Update $Q_\theta$ and $\varphi_{\texttt{s}}$ with $\nabla\mathcal{L}$

    \STATE Periodically update Target Network $Q_{\bar{\theta}}$
\ENDFOR
\STATE \textbf{return} $Q_\theta$
\end{algorithmic}
\end{algorithm}

\textbf{Loss weights.}
We fix $\lambda_{\texttt{safe}}$ and $\lambda_{\texttt{rank}}$ throughout training, without scheduling, warm-up, or online adaptation.
This fixed-weight design is consistent with the analysis in Sec.~\ref{sec:resurgence}.
The direct term of Eq.~\eqref{eq:bypass_gradient} is scaled by $\lambda_{\texttt{safe}}w^{\texttt{(s)}}_j\xi_t(a)$, while neither term contains the explicit Gated Fusion factor $w_j$; hence the bypass gradient need not vanish solely because $w_j\to0$ for any fixed $\lambda_{\texttt{safe}}>0$.
The magnitude of $\lambda_{\texttt{safe}}$ therefore controls the strength of the gate-bypassing supervision and can affect the recovery rate.


\textbf{Reward.}
The per-step reward is 
\begin{equation}
\begin{aligned}
r_t ={}&\;r_{\texttt{base}}
+\omega_{\texttt{speed}}\,r_{\texttt{speed}}
+\omega_{\texttt{risk}}\,r_{\texttt{risk}}\\
&+r_{\texttt{int},t}
-\omega_{\texttt{cr}}\,\mathbb{I}_{t}^{\texttt{cr}}
-\omega_{\texttt{off}}\,\mathbb{I}_{t}^{\texttt{off}}.
\end{aligned}
\label{eq:app_reward}
\end{equation}
Here, the coefficients $\omega_{\texttt{speed}}$, $\omega_{\texttt{risk}}$, $\omega_{\texttt{cr}}$, and $\omega_{\texttt{off}}$ are fixed nonnegative reward weights.
$r_{\texttt{base}}$ is a constant per-step progress reward.
The speed term $r_{\texttt{speed}}$ combines speed and acceleration bonuses with low-speed and deceleration penalties under CBF and headway gates.
The safety-shaping term $r_{\texttt{risk}}$ combines CBF-margin shaping, penalties for scarce admissible actions and close following, and recovery guidance.
After the first step of each episode, $r_{\texttt{int},t}$ sums the applicable action-change and unsafe-proposal penalties on non-dead-end transitions.
The indicators $\mathbb{I}_{t}^{\texttt{cr}}$ and $\mathbb{I}_{t}^{\texttt{off}}$ indicate collision termination and either an off-road event or a raw environment reward of at most $-0.99$, respectively.
Collision termination sets the step reward to $-\omega_{\texttt{cr}}$. 
Otherwise, if $\mathbb{I}_{t}^{\texttt{off}}=1$, the step reward is set to $-\omega_{\texttt{off}}$.
Algorithm~\ref{alg:training} summarizes the minibatch updates of \model\ using transitions collected online under shielded execution.

\section{Experiments}
\subsection{Experimental Setup}
\textbf{Baselines.}
We compare \model\ against (\romannumeral 1) \textbf{Double DQN}~\cite{van2016deep}, the multimodal backbone without the CBF shield; 
(\romannumeral 2) \textbf{Shield-DQN}, our backbone with the CBF shield defined in
Eq.~\eqref{eq:shield_operator} but without the \model\ objectives; 
and (\romannumeral 3) \textbf{OGM}, on-the-fly gradient modulation~\cite{peng2022balanced,wei2024fly} adapted to our shielded backbone.
All methods share the same backbone, training budget, and evaluation protocol.

\begin{table}[h]
\centering
\caption{Training and evaluation scenarios. The \textit{Standard} training scenario is shaded; all four scenarios are used for evaluation}
\footnotesize
\label{tab:scenarios}
\begin{tabularx}{\columnwidth}{l *{3}{>{\centering\arraybackslash}X}}
\toprule
Scenario & Vehicles & Density & Vehicle behavior \\
\midrule
Sparse   & 10 & Low    & Lane-keeping \\
\rowcolor{mycyan}
Standard & 20 & Medium & Lane-keeping \\
Dense    & 30 & High   & Lane-keeping \\
Unseen   & 20 & Medium & Lane-changing \\
\bottomrule
\end{tabularx}
\end{table}

\textbf{Evaluation Protocol.}
\label{sec:eval}
We report Reward (episode return), Collision (crash rate), Speed, Distance, Lane Chg. (per km), and Policy Time (batch-one action-proposal latency).
At each visited state, we replace the CBF input with the neutral vector.
M-Safe is the percentage of resulting actions satisfying $\psi(x_t,a)\ge\delta$, and M-Agree is the percentage matching the full-input action; these counterfactual actions are not executed.
We evaluate each frozen policy greedily.
Policy Time is batch-one preprocessing-to-action latency on shared inputs (mean $\pm$ standard deviation over eight blocks of $1024$ calls), excluding CBF computation, shielding, diagnostics, and simulator steps.


\begin{figure*}[t]
\centering
\includegraphics[width=\textwidth]{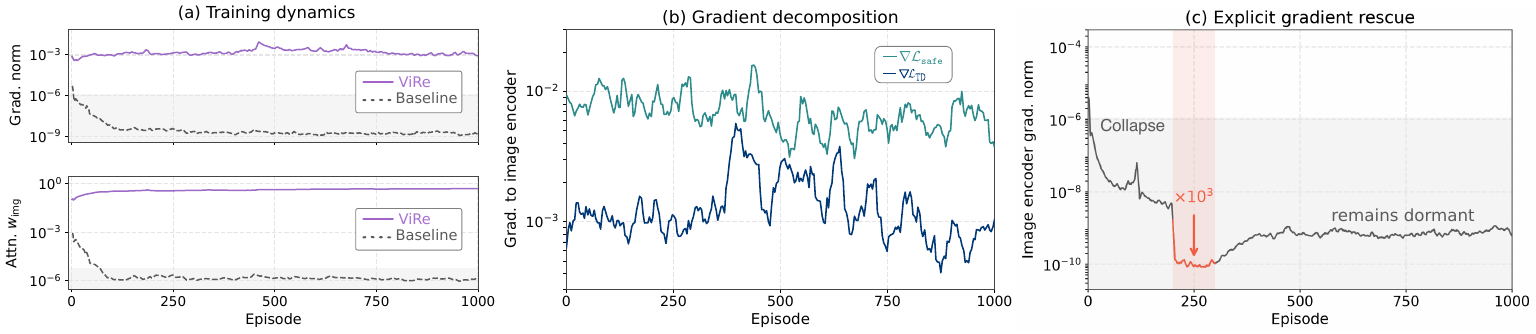}
\caption{Gradient resurgence analysis. (a) Image-modality gradient norm (top) and attention weight (bottom): the baseline collapses into dormancy while \model\ sustains both. 
(b) Unweighted per-loss gradient norms on the image encoder: before loss weighting, the raw gradient from $\mathcal{L}_{\texttt{safe}}$ exceeds that from $\mathcal{L}_{\texttt{TD}}$. 
(c) Pre-rescaling visual-gradient norm under fixed $10^{3}\times$ amplification of the collapsed baseline (red shading: intervention window).}
\label{fig:analysis}
\end{figure*}

\begin{table*}[!t]
\renewcommand{\arraystretch}{1.1}
\centering
\caption{Gradient resurgence statistics in the early ($1$--$200$), mid ($201$--$600$), and late ($601$--$1000$) episodes. $\overline{G}_{\texttt{img}}$: geometric-mean gradient norm; $R_{\texttt{img}}$: percentage of the total encoder gradient; $\overline{w}_{\texttt{img}}$: mean attention weight; 
Bypass/TD: median ratio of the unweighted gradient norms from $\mathcal{L}_{\texttt{safe}}$ and the gated TD loss, before applying the loss weights; 
Explicit: fixed $10^{3}\times$ amplification (episodes $200$--$299$), with gradient statistics recorded before rescaling. 
\textbf{Bold}: best; \underline{underline}: second best }
  \label{tab:resurgence}
  \tabcolsep 0.08in
  \small
  \begin{tabular}{l|ccc|ccc|ccc|ccc}
  \hline
  \multicolumn{1}{l|}{\multirow{2}{*}{\makecell[c]{Method}}}
  & \multicolumn{3}{c|}{\rule{0pt}{2.5ex}$\overline{G}_{\texttt{img}}$}
  & \multicolumn{3}{c|}{$R_{\texttt{img}}$(\%)}
  & \multicolumn{3}{c|}{$\overline{w}_{\texttt{img}}$(\%)}
  & \multicolumn{3}{c}{Bypass\,/\,TD} \\
  \cline{2-13}
  & \multicolumn{1}{c}{Early} & \multicolumn{1}{c}{Mid} & \multicolumn{1}{c|}{Late}
  & \multicolumn{1}{c}{Early} & \multicolumn{1}{c}{Mid} & \multicolumn{1}{c|}{Late}
  & \multicolumn{1}{c}{Early} & \multicolumn{1}{c}{Mid} & \multicolumn{1}{c|}{Late}
  & \multicolumn{1}{c}{Early} & \multicolumn{1}{c}{Mid} & \multicolumn{1}{c}{Late} \\
  \hline
  Baseline
  & $1.4\mathrm{e}{-8}$ & \underline{$2.1\mathrm{e}{-9}$} & \underline{$1.8\mathrm{e}{-9}$}
  &$<0.01$ &$<0.01$ &$<0.01$
  &$<0.01$ &$<0.01$ &$<0.01$
  & -- & --& -- \\
  Explicit
  & \underline{$1.7\mathrm{e}{-8}$} & $3.5\mathrm{e}{-10}$ & $7.1\mathrm{e}{-10}$
  & \underline{$0.02$} & $<0.01$ & $<0.01$
  & $<0.01$ & $<0.01$ & $<0.01$
  & -- & --& --\\
  \rowcolor{mycyan}
  \textbf{\model}
  &  $\bm{1.0\mathrm{e}{-3}}$ & $\bm{1.9\mathrm{e}{-3}}$ & $\bm{1.5\mathrm{e}{-3}}$
  & $\bm{13.4}$ & $\bm{23.2}$ &$\bm{35.5}$
 & $\bm{31.1}$ & $\bm{41.0}$ & $\bm{48.2}$
 & $9.1\times$ & $5.2\times$ & $5.5\times$\\
  \hline
  \end{tabular}
  \end{table*}

\textbf{Environment, Inputs, and Scenarios.}
All experiments are conducted in a customized four-lane highway-driving environment built on highway-env~\cite{highway-env}.
The ego vehicle interacts with background traffic and selects from five discrete actions: $\{\texttt{LANE\_LEFT},\texttt{IDLE},\texttt{LANE\_RIGHT},\texttt{FASTER},\texttt{SLOWER}\}$. 
An episode terminates upon collision, road departure, or reaching
$150$ decision steps.
All policies are trained only in the \textit{Standard} scenario and evaluated in the four scenarios listed in Table~\ref{tab:scenarios}.
The first three scenarios use lane-keeping vehicles with increasing traffic density, whereas \textit{Unseen} introduces lane-changing vehicles not encountered during training to evaluate generalization to unfamiliar behavior.
At each step, the policy receives three modalities: (\romannumeral 1) an \textit{image} modality comprising the four most recent grayscale front-view frames, each resized to $75\times300$, which provides short-term motion cues; (\romannumeral 2) a \textit{kinematic} tensor encoding the presence, position, velocity, and heading of the ego vehicle and up to $14$ surrounding vehicles; and (\romannumeral 3) a $5$-dimensional \textit{CBF} vector containing one safety score for each action.

\textbf{Implementation Details.}
All methods are implemented in PyTorch 2.11.0 under Ubuntu 24.04 and trained for $1000$ episodes on a server with an Intel Core i9-14900K CPU, an NVIDIA RTX PRO 6000 GPU, and $64$\,GB of RAM.
We use Adam with a learning rate of $10^{-3}$, a batch size of $256$, and a discount factor of $\gamma=0.99$.
The target network is copied from the online network every $1000$ environment steps and soft-updated with coefficient $0.01$ at other multiples of $10$.
A residual network and two MLPs encode the image, kinematic, and CBF inputs into $64$-, $64$-, and $32$-dimensional embeddings, respectively,
with LayerNorm applied to each. Gated Fusion uses a learnable temperature $\tau$ initialized at $1.5$ and clamped to $[1,10]$ in the forward pass. It projects the weighted concatenation to $64$ dimensions, and the Q Head outputs five action values. The Knowledge Head predicts future risk from the pre-fusion image and kinematic embeddings with attention floor $\eta=0.03$. 
CBF shielding uses $(\alpha,\delta)=(1,-1)$, with exploration rate $\epsilon(n)=0.1+0.899e^{-n/6250}$ after $n$ environment steps. DMM uses $(p,\bar c)=(0.1,120)$. The ranking margin and auxiliary loss weights are
$(m,\lambda_{\texttt{safe}},\lambda_{\texttt{rank}})=(0.10,0.005,0.01)$.
The knowledge target uses $H=10$, $(\kappa_1,\kappa_2,\kappa_{\texttt{kin}})=(0.70,0.30,0.25)$,
$(\mu_1,s_1,\mu_2,s_2)=(40,30,5,15)$, and $(z_{\max},y_{\min},y_{\max})=(20,0.02,0.98)$.
The reward uses $(r_{\texttt{base}},\omega_{\texttt{speed}},\omega_{\texttt{risk}}, \omega_{\texttt{cr}},\omega_{\texttt{off}})=(0.04,1,1,20,10)$, with a $0.02$ action-change cost and a $0.03$ unsafe-proposal cost.


\subsection{Visual-Gradient Resurgence Analysis}
\label{sec:exp_resurgence}
To test whether \model\ prevents visual-gradient dormancy and sustains visual-encoder learning, we track the visual modality under three settings:
(\romannumeral 1) \textit{Baseline}, with the Knowledge Head, DMM, and Ranking Supervision disabled; 
(\romannumeral 2) \textit{Explicit}, which multiplies the baseline visual-encoder gradients by a fixed factor of $10^{3}$ for 100 episodes starting at episode 200;
and (\romannumeral 3) the full \model.

\textbf{Collapse vs.\ resurgence.}
In the \textit{Baseline}, the visual-encoder gradient decays into dormancy and does not recover: its late-stage geometric-mean norm is $\overline{G}_{\texttt{img}}=1.8\times10^{-9}$, while both its gradient share $R_{\texttt{img}}$ and mean attention weight $\overline{w}_{\texttt{img}}$ remain below $0.01\%$ (Fig.~\ref{fig:analysis}(a), Table~\ref{tab:resurgence}).
A fixed $10^{3}\times$ amplification applied for 100 episodes fails to produce lasting resurgence: the pre-rescaling visual-encoder gradient continues to decay during the intervention and remains dormant after the amplification is removed (Fig.~\ref{fig:analysis}(c)).
For \textit{Explicit}, the late-stage norm is $7.1\times10^{-10}$.
By contrast, \model\ maintains active visual-encoder gradients throughout training: from the early to the late stage, the visual gradient share $R_{\texttt{img}}$ increases from $13.4\%$ to $35.5\%$, while the mean visual attention weight $\overline{w}_{\texttt{img}}$ increases from $31.1\%$ to $48.2\%$.
This contrast indicates that the tested fixed $10^{3}\times$, 100-episode amplification does not produce lasting resurgence, whereas \model\ sustains visual learning through gate-bypassing and gate-reallocation signals.

\textbf{Where the resurgent gradient comes from.}
Before applying the loss weights, the gradient induced by $\mathcal{L}_{\texttt{safe}}$ is $9.1$, $5.2$, and $5.5$ times the gated TD gradient in the early, mid, and late stages, respectively (Fig.~\ref{fig:analysis}(b)).
After applying $\lambda_{\texttt{safe}}=0.005$, the weighted bypass-to-TD norm ratios are $4.6\%$, $2.6\%$, and $2.8\%$, respectively.
Thus, the bypass does not dominate the update magnitude but provides a gate-independent corrective signal.
In the tested setting, explicit amplification rescales only the already attenuated gated gradient and introduces no gate-independent gradient path; visual suppression persists after the intervention is removed. 
In contrast, the bypass signal reaches the visual encoder without being multiplied by the Gated Fusion weight (Eq.~\eqref{eq:grad_decomp}), while its Action-Conditioned Fusion coefficient is bounded below by $\eta$. 
The gate-independent signal supports visual-encoder learning under low visual attention, while DMM encourages attention reallocation toward vision and Ranking Supervision reinforces CBF-derived action preferences under masking.

\subsection{Overall Performance Comparison}
\begin{table*}[t]
\centering
\caption{Overall performance across all four highway-driving scenarios. Values are reported as mean $\pm$ standard deviation. Driving metrics
use three $100$-episode runs, whereas Policy Time uses eight $1024$-call blocks. Policy-Time ties in the reported mean are broken
by the reported standard deviation.  $\uparrow$ ($\downarrow$) indicates that higher (lower) is better. \textbf{Bold}: best; \underline{underline}: second best }
\small
\label{tab:full_results}
\renewcommand{\arraystretch}{1.1}
\setlength{\tabcolsep}{4.3pt}
\resizebox{0.99\textwidth}{!}{%
\begin{tabular}{l!{\color{black}\vrule}l!{\color{black}\vrule}cccccc}
\toprule
\textbf{Scenario} & \textbf{Method}
& \textbf{Reward} $\uparrow$
& \textbf{Collision} (\%) $\downarrow$
& \textbf{Speed} (m/s) $\uparrow$
& \textbf{Distance} (m) $\uparrow$
& \textbf{Lane Chg.} (/km) $\downarrow$
& {\textbf{Policy Time} (ms) $\downarrow$} \\
\midrule
\multirow{4}{*}{Standard}
& Double DQN  &$1.28 \pm 0.22$  &\underline{$92.33 \pm 0.47$}  &$\bm{22.94} \pm \bm{0.36}$  &$618.37 \pm 38.91$ &$4.54 \pm 0.17$ &$\bm{0.899} \pm \bm{0.003}$ \\
& Shield-DQN &\underline{$1.34 \pm 0.02$} &$\bm{0.00} \pm \bm{0.00}$  &$18.26 \pm 0.07$  &\underline{$1364.41 \pm 5.56$}  &$4.94 \pm 0.16$ &\underline{$0.900 \pm 0.003$} \\
& OGM &$0.95 \pm 0.07$ &$\bm{0.00} \pm \bm{0.00}$ &$17.71 \pm 0.14$ &$1323.97 \pm 10.41$ &$\bm{3.88} \pm \bm{0.07}$ &\underline{$0.900 \pm 0.003$}\\
& \cellcolor{mycyan}\textbf{\model}
  & \cellcolor{mycyan}$\bm{1.54} \pm \bm{0.02}$        & \cellcolor{mycyan}$\bm{0.00} \pm \bm{0.00}$  & \cellcolor{mycyan}\underline{$18.58 \pm 0.03$}
  & \cellcolor{mycyan} $\bm{1388.61} \pm \bm{2.57}$       & \cellcolor{mycyan} \underline{$4.18 \pm 0.00$}
  & \cellcolor{mycyan}$\bm{0.899} \pm \bm{0.003}$ \\
\midrule
\multirow{4}{*}{Sparse}
&Double DQN     &$2.48 \pm 0.61$ &$79.00 \pm 8.49$  &$\bm{23.22} \pm \bm{0.01}$ &$702.81 \pm 94.02$ &$\bm{2.68} \pm \bm{0.33}$ &$\bm{0.899} \pm \bm{0.001}$ \\
& Shield-DQN &\underline{$4.55 \pm 0.28$}  &$\bm{0.00} \pm \bm{0.00}$  &$20.95 \pm 0.30$ & $\underline{1563.95 \pm 22.95}$ &$5.02 \pm 0.26$&\underline{$0.899 \pm 0.002$}  \\
& OGM &$3.75 \pm 0.05$ &\underline{$1.00 \pm 0.00$} &$20.28 \pm 0.04$ &$1511.93 \pm 2.26$ &$\underline{2.97 \pm 0.06}$ &$0.901 \pm 0.003$\\
& \cellcolor{mycyan}\textbf{\model}
  & \cellcolor{mycyan}$\bm{4.85} \pm \bm{0.06}$ & \cellcolor{mycyan}$\bm{0.00} \pm \bm{0.00}$
 & \cellcolor{mycyan}$\underline{21.32 \pm 0.03}$
  & \cellcolor{mycyan}$\bm{1591.89} \pm \bm{2.11}$ & \cellcolor{mycyan}$3.08 \pm 0.00$ 
  & \cellcolor{mycyan}$0.900 \pm 0.001$ \\
\midrule
\multirow{4}{*}{Dense}
& Double DQN   &$0.87 \pm 0.16$ &\underline{$94.00 \pm 1.41$}  &$\bm{22.28} \pm \bm{0.51}$ &$535.23 \pm 25.35$ &$4.61 \pm 0.18$ & $\bm{0.898} \pm \bm{0.002}$ \\
& Shield-DQN &\underline{$1.29 \pm 0.04$} &$\bm{0.00} \pm \bm{0.00}$  &$18.15 \pm 0.01$ &$\underline{1356.07 \pm 0.46}$ &$6.96 \pm 0.11$ &$\bm{0.898} \pm \bm{0.002}$ \\
& OGM &$0.92 \pm 0.04$ &$\bm{0.00} \pm \bm{0.00}$ &$17.72 \pm 0.08$ &$1324.78 \pm 5.97$ &$\bm{3.91} \pm \bm{0.03}$ &$0.900 \pm 0.002$ \\
& \cellcolor{mycyan}\textbf{\model}
  & \cellcolor{mycyan}$\bm{1.50} \pm \bm{0.04}$ & \cellcolor{mycyan}$\bm{0.00} \pm \bm{0.00}$
 & \cellcolor{mycyan}$\underline{18.61 \pm 0.05}$
  & \cellcolor{mycyan}$\bm{1390.89} \pm \bm{3.94}$ & \cellcolor{mycyan}$\underline{4.25 \pm 0.06}$
  & \cellcolor{mycyan}\underline{$0.899 \pm 0.001$} \\
\midrule
\multirow{4}{*}{Unseen}
& Double DQN    &$0.97 \pm 0.16$ &\underline{$96.00 \pm 2.83$} & $\bm{22.52} \pm \bm{0.20}$ &$557.09 \pm 23.48$ &$4.44 \pm 0.06$ &$\bm{0.899} \pm \bm{0.002}$ \\
& Shield-DQN &$\underline{1.28 \pm 0.03}$ &$\bm{0.00} \pm \bm{0.00}$  &$18.19 \pm 0.06$ &$\underline{1358.62 \pm 4.14}$ &$6.82 \pm 0.03$ &\underline{$0.900 \pm 0.002$} \\
&OGM &$0.91 \pm 0.02$ &$\bm{0.00} \pm \bm{0.00}$ &$17.69 \pm 0.02$ &$1322.74 \pm 1.84$ &$\bm{3.76} \pm \bm{0.01}$ &\underline{$0.900 \pm 0.002$} \\
& \cellcolor{mycyan}\textbf{\model}
  & \cellcolor{mycyan}$\bm{1.47} \pm \bm{0.02}$ & \cellcolor{mycyan}$\bm{0.00} \pm \bm{0.00}$
 & \cellcolor{mycyan}$\underline{18.47 \pm 0.01}$
  & \cellcolor{mycyan}$\bm{1380.74} \pm \bm{2.35}$ & \cellcolor{mycyan}$\underline{4.08 \pm 0.02}$
  & \cellcolor{mycyan}\underline{$0.900 \pm 0.002$} \\
  \bottomrule
\end{tabular}}
\end{table*}

\begin{table}[t]
\centering
\setlength{\tabcolsep}{3pt}
\renewcommand{\arraystretch}{1.2}
\caption{Ablation study. M-Safe (M-Agree): percentage of decisions remaining safe (matching the full-input choice) when the CBF input is masked with a neutral value at test time. w/o: without; LC: Lane Chg. \textbf{Bold}: best; \underline{underline}: second best}
\small
\label{tab:ablation}
\begin{tabular}{lccccc}
\toprule
Variants &Reward $\uparrow$ &Speed $\uparrow$ &LC $\downarrow$ &M-Safe $\uparrow$ &M-Agree $\uparrow$ \\
\midrule
\textcircled{1} w/o $\mathcal{L}_{\texttt{safe}}$     & 0.99 & 17.62 &\textbf{3.22} & 91.8 &\underline{64.3} \\
\textcircled{2} w/o DMM  & 0.44 & 17.01 & 4.39 & \textbf{99.3} & 27.3 \\
\textcircled{3} w/o $\mathcal{L}_{\texttt{rank}}$ &0.75  &17.50  &\underline{3.30} &85.3  &53.2  \\
\textcircled{4} shuffled  $\mathrm{y}_{\texttt{s}}$ &0.70 &17.04 &5.19 &90.3 &46.6\\
\textcircled{5} w/o all      &\underline{1.34} & \underline{18.26} & 4.94 & 89.8 & 23.4 \\
\rowcolor{mycyan}
\textcircled{6} \textbf{\model} &\textbf{1.54}  &\textbf{18.58}  &4.18 &\underline{97.2}  &\textbf{79.4} \\
\bottomrule
\end{tabular}
\end{table}

\begin{figure*}[t]
\centering
\includegraphics[width=1\textwidth]{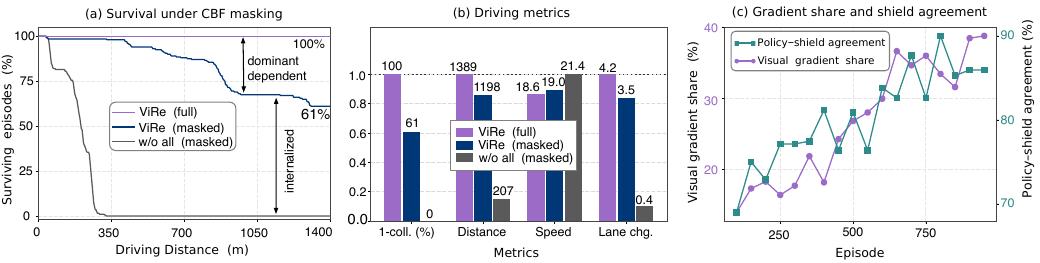}
\caption{Knowledge internalization in the \textit{Standard} scenario.
Panels (a) and (b) summarize 200 evaluation episodes per condition.
For the masked conditions, the CBF input is replaced by the neutral
vector and the runtime shield is disabled.
(a) Collision-free survival versus driving distance.
(b) Normalized driving metrics, with collision reported as
$1-\text{collision rate}$, comparing
\textit{\model\ (full)}, \textit{\model\ (masked)}, and
\textit{w/o all (masked)}.
 (c) Visual gradient share and policy--shield agreement over one
training run, where policy--shield agreement denotes the percentage
of sampled training states for which the full-input $Q$-greedy action is unchanged by the runtime shield.}
\label{fig:internalization}
\end{figure*}

\begin{figure*}[t]
\centering
\includegraphics[width=\textwidth]{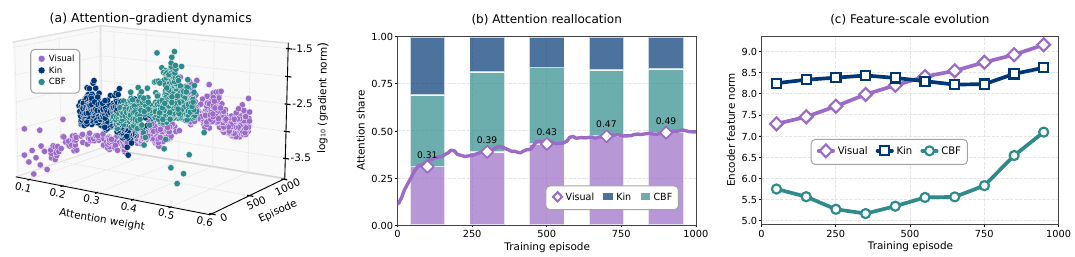}
\caption{Mechanism diagnostics for \model\ in one training run under the \textit{Standard} scenario.
(a) Three-dimensional scatter of attention weight, training episode, and $\log_{10}$ total encoder-gradient norm for each modality.
(b) Phase-averaged modality attention shares over five training intervals, with the 21-episode moving-average visual-attention trajectory overlaid; diamonds mark phase means.
(c) Evolution of median encoder feature norms over training.}
\label{fig:mechanism}
\end{figure*}

Table~\ref{tab:full_results} reports driving, safety, and policy-latency results across the four scenarios defined in Table~\ref{tab:scenarios}. In this comparison, the shielded methods retain the full CBF input and runtime shield. All methods exhibit comparable Policy Time, ranging
from $0.898$ to $0.901$\,ms, indicating that \model\ introduces no measurable policy action-proposal overhead. This is consistent with the training-only role of the Knowledge Head and auxiliary objectives, which leave the deployed Q-policy architecture unchanged.
The unshielded Double DQN achieves the highest speed ($22.28$--$23.22$\,m/s) but collides in $79\%$--$96\%$ of episodes. In contrast, \model\ records zero collisions across all four scenarios and achieves the highest reward and longest driving distance among the shielded methods. Its reward advantage over Shield-DQN/OGM is $1.54$ vs.\ $1.34$/$0.95$ in \textit{Standard} and $1.47$ vs.\ $1.28$/$0.91$ in \textit{Unseen}, indicating that the improvement extends to lane-changing traffic not encountered during training.  
With the results in Sec.~\ref{sec:exp_resurgence}, these gains suggest that maintaining visual learning enables the policy to exploit scene information that remains underused when the visual encoder collapses.


\subsection{Ablation Study}
To assess the contribution of each \model\ component, we conduct component ablations and a target-shuffling control in \textit{Standard} (Table~\ref{tab:ablation}).
Variants \textcircled{1}--\textcircled{3} remove the Knowledge Head loss $\mathcal{L}_{\texttt{safe}}$, DMM, and Ranking Supervision, respectively.
Specifically, \textcircled{2} sets the Bernoulli masking probability to $p=0$, while retaining the separate masked forward pass used by Ranking Supervision.
Variant \textcircled{4} retains the Knowledge Head and its auxiliary-gradient path but replaces the CBF-derived Knowledge Target $\mathrm{y}_{\texttt{s}}$ in Eq.~\eqref{eq:safe_target} with a shuffled target, testing whether the benefit arises from task-relevant knowledge rather than from an auxiliary gradient alone.
Variant \textcircled{5} removes all three components, whereas \textcircled{6} is the full \model.
Relative to the full \model\ (\textcircled{6}, $79.4\%$ M-Agree), variants \textcircled{1}--\textcircled{4} reduce M-Agree to $64.3\%$, $27.3\%$, $53.2\%$, and $46.6\%$, respectively, while the shielded backbone without the \model\ components (\textcircled{5}) reaches only $23.4\%$.
The drop in M-Agree from $79.4\%$ to $46.6\%$ under the shuffled Knowledge Target (\textcircled{4}) suggests that task-relevant supervision is important beyond merely providing an auxiliary gradient. Removing Ranking Supervision (\textcircled{3}) also reduces the reward from $1.54$ to $0.75$. Without DMM, variant \textcircled{2} achieves the highest M-Safe ($99.3\%$) but only $27.3\%$ M-Agree, showing that a high safe-action rate does not imply preservation of the full-input policy's decision preferences.
Together, the three components play complementary roles, and their combination achieves the highest reward and M-Agree.


\subsection{From Resurgence to Internalization}
If task-relevant CBF knowledge has been internalized, the policy should retain useful decision behavior when both the CBF input and the runtime shield are unavailable.
To test this condition, we replace the CBF input with the neutral vector and disable the shield, so that actions selected under the masked observation are executed.
Fig.~\ref{fig:internalization}(a) plots the percentage of episodes
collision-free beyond each distance; Fig.~\ref{fig:internalization}(b) compares four driving metrics under the full-input and masked conditions.
When both the CBF input and the shield are removed, the shielded backbone trained without the \model\ components (\textit{w/o all (masked)}) crashes in every episode within approximately $350$\,m, revealing its strong dependence on the removed CBF-based information and intervention.
By contrast, \textit{\model\ (masked)} remains collision-free through $61\%$ of the episodes and retains driving distance, speed, and lane-change behavior close to those of \textit{\model\ (full)}, indicating substantially more graceful degradation without the CBF-based input and intervention.
At the decision level, \model\ achieves $97.2\%$ M-Safe and $79.4\%$ M-Agree, compared with $89.8\%$ and $23.4\%$, respectively, for the shielded backbone without the \model\ components (\textcircled{5} in Table~\ref{tab:ablation}). This result shows that its full-input decisions are substantially better preserved under masking.
Fig.~\ref{fig:internalization}(c) shows the visual gradient share and full-input policy--shield agreement increasing together over training.
The masked evaluations in Fig.~\ref{fig:internalization}(a)--(b) and Table~\ref{tab:ablation} provide behavioral evidence consistent with partial knowledge internalization in the \textit{Standard} scenario.

\subsection{Mechanism Analysis}
To understand the dynamics underlying visual-gradient resurgence, we examine the training process from three complementary perspectives (Fig.~\ref{fig:mechanism}).
First, Fig.~\ref{fig:mechanism}(a) presents each modality in a three-dimensional space defined by attention weight, training episode, and the logarithm of the total encoder-gradient norm.
In this run, all three modalities exhibit a positive association between attention and total encoder-gradient magnitude, consistent with the attention--gradient coupling in Eq.~\eqref{eq:gated_gradient} that underlies the suppression loop.
Second, Fig.~\ref{fig:mechanism}(b) combines phase-averaged modality attention shares over five training intervals with a smoothed visual-attention trajectory (21-episode moving average).
The overlaid visual-attention trajectory starts near $0.11$ and rises toward $0.50$. From the first to the last phase, the phase-averaged visual share increases from $0.31$ to $0.49$ and becomes the largest
component, while the kinematic and CBF shares change from $0.31$ and $0.38$ to $0.17$ and $0.34$, respectively.
Third, Fig.~\ref{fig:mechanism}(c) summarizes the median encoder feature norm of each modality over ten successive, non-overlapping training windows.
Across these windows, the median visual feature norm increases from approximately $7.3$ to $9.2$ and exceeds the kinematic median from episodes $501$--$600$ onward, showing that visual-gradient resurgence is accompanied by a sustained change in visual feature scale.
These findings demonstrate that  \model\ exhibits sustained rather than transient visual resurgence: increasing visual attention is accompanied by continued visual-encoder gradients and a persistent rise in visual feature scale.

\section{Conclusion} 
In this work, we propose \model\ (Visual Resurgence) to tackle the self-reinforcing gradient suppression problem in attention-based multimodal RL. 
First, we provide a gradient-level analysis of modality suppression and identify a self-reinforcing attention--gradient loop consistent with the observed training dynamics.
Second, \model\ casts the dominant modality's safety knowledge as a learning target; the resulting prediction error provides a gate-bypassing gradient, while dominant-modality masking and ranking supervision promote gate reallocation.
Third, experiments on safety-shielded highway driving show that \model\ restores visual attention and sustains active visual-encoder gradients without explicit gradient monitoring or rescaling, while improving reward and driving distance across diverse scenarios.
When both the dominant structured input and the runtime shield are removed, \model\ degrades more gracefully than the shielded backbone without its components, indicating that the remaining perceptual representations retain task-relevant knowledge acquired from that modality.
Our study currently focuses on visual modality suppression in highway driving.
We hope that the insights and approach presented in this work will inspire further research on visual modality learning in multimodal reinforcement learning and related vision-based decision-making tasks.

\bibliographystyle{IEEEtran} 
\bibliography{main}
\vfill
\end{document}